\documentclass[sigconf,nonacm,natbib=true,balance=false]{acmart}

\usepackage{array}
\usepackage{multirow}
\usepackage{float}
\usepackage{placeins}
\usepackage{zref-user,zref-savepos,zref-abspage}
\usepackage{tikz}
\usetikzlibrary{arrows.meta,positioning}

\newcommand{\RevFinLimit}{0.005}
\newcommand{\RevMaxWidth}{128}

\newcommand{\RevBatchFlag}{7}

\newcommand{\RevBatchPairs}{64}

\newcommand{\RevDraws}{2000}

\newcommand{\RevHashed}{54}
\newcommand{\RevGenerated}{38}
\newcommand{\RevPrimaryLabels}{24}

\newcommand{\RevPartialRuns}{10}

\newcommand{\RevBatchPower}{5}

\newcommand{\RevIssue}{272}

\newcommand{\StudySame}{13}

\newcommand{\StudyGainN}{16}

\newcommand{\StudyLeadB}{+19.92}

\newcommand{\StudyLagB}{\ensuremath{-0.64}}

\newcommand{\StudyKlossA}{2.27}
\newcommand{\StudyKlossB}{20.56}
\newcommand{\StudyKeditA}{3.85}
\newcommand{\StudyKeditB}{40.86}

\newcommand{\StudyDlo}{\ensuremath{-0.13}}
\newcommand{\StudyDhi}{+1.59}

\newcommand{\StudyGridK}{\ensuremath{\{10^{-2},10^{-3},10^{-4}\}}}

\newcommand{\StudyKVal}{42}

\newcommand{\StudyRtN}{6}

\newcommand{\StudyKeff}{0.0004 and 0.0016}
\newcommand{\StudyKpeff}{0.04 and 0.15}

\newcommand{\StudyEndA}{11/645}

\newcommand{\StudyGateA}{78.78}
\newcommand{\StudyBothA}{78.78}
\newcommand{\StudyGateB}{72.06}
\newcommand{\StudyBothB}{72.02}

\newcommand{\StudyDgrid}{\ensuremath{\{10^{-3},10^{-4},10^{-5}\}}}
\newcommand{\StudyDdrop}{\ensuremath{\{0.05,0.1,0.2,0.3\}}}

\newcommand{\StudyBgrid}{\ensuremath{\{10^{-3},2\times10^{-3},10^{-4}\}}}

\newcommand{\StudyBseed}{3407}

\newcommand{\StudyDBatch}{256}
\newcommand{\StudyDSmall}{64}

\newcommand{\StudyLearnA}{770}
\newcommand{\StudyLearnB}{3,818}

\newcommand{\StudyTopK}{5}
\newcommand{\StudySoft}{0.8}

\newcommand{\StudyTableI}{83.23}
\newcommand{\StudyRefDKT}{75.49}

\newcommand{\StudyScaleTxt}{89.49}

\newcommand{\StudyProbeEx}{99.97}

\newcommand{\StudyFinExPct}{27.79}

\newcommand{\StudyFinConditional}{73.43}

\newcommand{\StudyOofGap}{9.12}
\newcommand{\StudyHistGap}{8.63}

\newcommand{\StudyPaperDrop}{0.1}

\newcommand{\StudyOldEd}{26.61--28.31}
\newcommand{\StudyControls}{12/12}
\newcommand{\StudyFoldZero}{0}

\newcommand{\StudyAuditedN}{32}
\newcommand{\StudyNativeN}{27}

\newcommand{\StudyRtB}{\ensuremath{-0.60~[-0.72,-0.49]}}

\newcommand{\StudyIrMean}{\ensuremath{+1.38~[1.21,1.56]}}
\newcommand{\StudyIrConference}{+3.26}
\newcommand{\StudyIrPreprint}{+0.97}

\newcommand{\StudyFinEarly}{0.89--0.90}
\newcommand{\StudyPortA}{66.25}
\newcommand{\StudyPortB}{77.09}

\newcommand{\StudyRosterLo}{114}
\newcommand{\StudyRosterHi}{3,818}
\newcommand{\StudyPublishedQ}{0.02}
\newcommand{\StudyBundleOld}{80.77}
\newcommand{\StudyBundleNew}{81.19}

\newcommand{\KeenProofCountA}{15}

\newcommand{\KeenProofPeakB}{\ensuremath{2.04\times10^{-5}}}

\newcommand{\KeenProofTol}{\ensuremath{10^{-6}}}

\newcommand{\DrawCheckOriginal}{0.032}

\newcommand{\FinerCheckGap}{8.515}
\newcommand{\FinerCheckCoverage}{95}
\newcommand{\FinerCheckLow}{7.953}
\newcommand{\FinerCheckHigh}{9.099}

\newcommand{\PrintInitialA}{0.031}
\newcommand{\PrintInitialB}{0.027}
\newcommand{\PrintCommon}{16.17}
\newcommand{\PrintCodeGap}{8.61}

  \newcommand{\SuppURL}{public release to follow}
\newcommand{\RowScoreA}{AS2009 & 86.06 & 86.11 (0.20) & +0.05 & yes \\}
\newcommand{\RowScoreB}{AS2015 & 82.14 & 92.49 (1.46) & +10.35 & no \\}
\newcommand{\RowScoreC}{AS2009 & 86.06 & 85.45 (0.18) & $-$0.61 & no \\}
\newcommand{\RowScoreD}{AS2015 & 82.14 & 88.12 (1.28) & +5.98 & no \\}
\newcommand{\RowScoreE}{AS2009 & 83.23 & 89.40 (0.07) & +6.17 & no \\}
\newcommand{\RowScoreF}{AS2009 & 78.98 & 78.61 (0.09) & $-$0.37 & no \\}
\newcommand{\RowScoreG}{NIPS34 & 80.46 & 79.97 (0.05) & $-$0.49 & no \\}
\newcommand{\RowScoreH}{EdNet & 73.53 & 73.18 (0.06) & $-$0.35 & no \\}
\newcommand{\RowScoreI}{AS2009 & 78.98 & 78.91 (0.11) & $-$0.07 & yes \\}
\newcommand{\RowScoreJ}{NIPS34 & 80.46 & 80.39 (0.05) & $-$0.07 & yes \\}
\newcommand{\RowScoreK}{EdNet & 73.53 & 73.43 (0.07) & $-$0.10 & yes \\}
\newcommand{\RowAnchorA}{AS2015 & sparseKT, soft & 73.79 & 72.19 & 71.82 (0.06) & $-$1.97 \\}
\newcommand{\RowAnchorB}{ & sparseKT, top-$K$ & 75.01 & 72.03 & 71.93 (0.04) & $-$3.08 \\}
\newcommand{\RowAnchorC}{ & SAKT & 71.14 & 71.14 & 70.49 (0.07) & $-$0.65 \\}
\newcommand{\RowAnchorD}{NIPS34 & sparseKT, soft & 80.33 & 79.94 & 79.16 (0.04) & $-$1.17 \\}
\newcommand{\RowAnchorE}{ & sparseKT, top-$K$ & 80.43 & 79.97 & 79.37 (0.04) & $-$1.06 \\}
\newcommand{\RowAnchorF}{ & SAKT & 75.17 & 75.17 & 74.55 (0.08) & $-$0.62 \\}
\newcommand{\RowAnchorG}{ & AT-DKT & 78.16 & 78.16 & 77.72 (0.05) & $-$0.44 \\}
\newcommand{\RowAnchorH}{ & DKT & 76.89 & 76.89 & 76.58 (0.03) & $-$0.31 \\}
\newcommand{\RowAnchorI}{Algebra & AT-DKT & 82.46 & 82.46 & 82.11 (0.11) & $-$0.35 \\}
\newcommand{\RowAnchorJ}{ & DKT & 81.49 & 81.49 & 81.00 (0.10) & $-$0.49 \\}
\newcommand{\RowAnchorK}{Bridge & AT-DKT & 81.05 & 81.05 & 80.68 (0.08) & $-$0.37 \\}
\newcommand{\RowAnchorL}{ & DKT & 80.15 & 80.15 & 79.60 (0.07) & $-$0.55 \\}
\newcommand{\RowGainA}{AS2009 & +1.32 & +1.69 [1.48, 1.93] & yes \\}
\newcommand{\RowGainB}{AS2015 & +9.32 & +19.92 [19.43, 20.44] & yes \\}
\newcommand{\RowGainC}{AS2015 & +3.26 (0.97) & +1.38 [1.21, 1.56]$^{*}$ & yes \\}
\newcommand{\RowGainD}{NIPS34 & +5.21 (4.79) & +4.72 [4.37, 5.08] & yes \\}
\newcommand{\RowGainE}{Algebra & +0.97 & +1.11 [0.96, 1.29] & yes \\}
\newcommand{\RowGainF}{Bridge & +0.90 & +1.08 [0.89, 1.30] & yes \\}
\newcommand{\RowGainG}{NIPS34 & +1.27 & +1.14 [1.04, 1.24] & yes \\}
\newcommand{\RowGainH}{AS2009 & +0.20 & +0.34 [0.05, 0.64] & yes \\}
\newcommand{\RowGainI}{NIPS34 & +0.02 & $-$0.16 [$-$0.25, $-$0.09] & no \\}
\newcommand{\RowGainJ}{EdNet & +0.82 & +1.35 [1.14, 1.59] & yes \\}
\newcommand{\RowGainK}{AS2009 & +0.45 & +0.56 [0.33, 0.81]$^{\S}$ & yes \\}
\newcommand{\RowGainL}{NIPS34 & +0.13 & $-$0.13 [$-$0.24, $-$0.03] & no \\}
\newcommand{\RowGainM}{EdNet & +6.32 & +5.19 [4.71, 5.71] & yes \\}
\newcommand{\RowGainN}{AS2009 & +1.54 & +1.26 [1.00, 1.52] & yes \\}
\newcommand{\RowGainO}{NIPS34 & +0.11 & $-$0.13 [$-$0.21, $-$0.05] & no \\}
\newcommand{\RowGainP}{EdNet & +7.54 & +7.06 [6.59, 7.48] & yes \\}
\newcommand{\RowRepairA}{KeenKT vs AKT, AS2009 & 86.06 & 84.74 & +1.32 & 86.11 & 84.42 & +1.69 [1.48, 1.93] & 83.84 & $-$0.57 [$-$0.76, $-$0.38]$^{\S}$ \\}
\newcommand{\RowRepairB}{\quad first concept of each attempt & --- & --- & --- & 80.67 & 78.15 & +2.52 [2.22, 2.85] & 77.45 & $-$0.70 [$-$0.97, $-$0.45] \\}
\newcommand{\RowRepairC}{KeenKT vs AKT, AS2015 & 82.14 & 72.82 & +9.32 & 92.49 & 72.58 & +19.92 [19.43, 20.44] & 71.93 & $-$0.64 [$-$0.75, $-$0.53] \\}
\newcommand{\RowRepairD}{FINER vs DKT, AS2009 (FINER's data) & 83.23 & 75.49 & +7.74 & 89.40 & 80.96 & +8.44$^{\ddagger}$ & 80.77 & $-$0.19$^{\ddagger}$ \\}
\newcommand{\RowKeenA}{AS2009 & 86.11 & 83.84 & 2.27 [2.10, 2.48] & 3.85 \\}
\newcommand{\RowKeenB}{AS2015 & 92.49 & 71.93 & 20.56 [20.07, 21.08] & 40.86 \\}
\newcommand{\RowKeenC}{AS2009 & 85.45 & 83.71 & 1.74 [1.58, 1.91] & 2.84 \\}
\newcommand{\RowKeenD}{AS2015 & 88.12 & 71.95 & 16.17 [15.66, 16.73] & 31.21 \\}
\newcommand{\RowKeenE}{Algebra & 93.44 & 93.08 & 0.35 [0.31, 0.41] & 0.67 \\}
\newcommand{\RowKeenF}{Bridge & 83.27 & 80.99 & 2.28 [2.16, 2.41] & 3.59 \\}
\newcommand{\RowKeenG}{NIPS34 & 86.79 & 80.35 & 6.44 [6.21, 6.67] & 14.63 \\}
\newcommand{\RowKeenH}{AS2009 & 83.48 & 81.69 & 1.78 [1.62, 1.97] & --- \\}
\newcommand{\RowKeenI}{AS2015 & 82.63 & 72.14 & 10.49 [10.12, 10.90] & --- \\}
\newcommand{\RowKeenJ}{AS2009 & 80.59 & 78.78 & 1.81 & 2.28 \\}
\newcommand{\RowKeenK}{AS2015 & 77.72 & 72.02 & 5.70 & 10.96 \\}
\newcommand{\RowCaseA}{DKT & 7.08 & 98.42 \\}
\newcommand{\RowCaseB}{AKT & 2.50 & 99.35 \\}
\newcommand{\RowCaseC}{FINER & 98.79 & 98.37 \\}
\newcommand{\RowCaseD}{FINER, reuse & 100.00 & 98.67 \\}
\newcommand{\RowCaseE}{FINER, no reuse & 1.13 & 99.71 \\}
\newcommand{\RowFinerA}{reuse & 89.40 (0.07) & 83.47 (1.80) & 55.19 (0.21) \\}
\newcommand{\RowFinerB}{no reuse & 80.77 (0.11) & 66.25 (0.55) & 55.17 (0.21) \\}
\newcommand{\RowFinerC}{no reuse, out-of-fold & 81.19 (0.11) & 77.09 (0.19) & 72.40 (0.20) \\}
\newcommand{\RowFinerD}{reuse, out-of-fold & 90.31 (0.10)$^{*}$ & 89.82 (0.04) & --- \\}
\newcommand{\RowFinerE}{DKT & 80.96 (0.15) & --- & --- \\}
\newcommand{\RowAuditA}{each of five network faults & \multicolumn{2}{c}{48/48} \\}
\newcommand{\RowAuditB}{answer in a cached table & \multicolumn{2}{c}{0/48} \\}
\newcommand{\RowAuditC}{known network paths & \multicolumn{2}{c}{12/12} \\}
\newcommand{\RowAuditD}{pass & 27 & 27 \\}
\newcommand{\RowAuditE}{pass with unverified inputs & 3 & 3 \\}
\newcommand{\RowAuditF}{fail (ATKT, SKVMN) & 2 & 2 \\}
\newcommand{\RowAuditG}{IR, web and data-mining venues: pass & 9/10 & 9/10 \\}
\newcommand{\RowUnitA}{EdNet & 56.0\% & 93.85--94.32 & 70.75--72.10 & 65.78--67.71 \\}
\newcommand{\RowUnitB}{Algebra & 30.9\% & 91.34--92.51 & 81.69--83.13 & 80.71--82.03 \\}
\newcommand{\RowUnitC}{AS2009 & 15.6\% & 82.54--84.69 & 77.09--78.54 & 76.80--78.24 \\}
\newcommand{\RowUnitD}{NIPS34 & 1.2\% & 79.62--80.47 & 79.39--79.99 & 79.38--79.96 \\}
\newcommand{\RowUnitE}{Bridge & 0.4\% & 80.38--81.44 & 80.37--81.33 & 80.38--81.33 \\}
\newcommand{\RowEdnetA}{AKT & 72.10 & 56.39 & 67.75 & 94.24 \\}
\newcommand{\RowEdnetB}{simpleKT & 71.01 & 56.96 & 65.80 & 94.01 \\}
\newcommand{\RowEdnetC}{sparseKT & 70.76 & 57.29 & 65.82 & 93.76 \\}
\newcommand{\RowEdnetD}{DTransformer & 71.63 & 56.06 & 66.59 & 94.14 \\}
\newcommand{\FinalLargeMisses}{+5.98, +6.17 and +10.35}
\newcommand{\FinalDenMiss}{0.35 to 0.49}
\newcommand{\FinalKeenHalf}{2.9}
\newcommand{\FinalPlainReleased}{78.69, 80.15 and 73.07}
\newcommand{\FinalWindowRestricted}{78.61, 79.99 and 73.18}
\newcommand{\FinalAnchorVariants}{1.97 and 3.08}
\newcommand{\FinalAnchorSakt}{0.65}
\newcommand{\FinalAnchorRest}{0.31 to 1.17}
\newcommand{\FinalReleasedNips}{+0.16, +0.20 and +0.21}
\newcommand{\FinalKeenLead}{+19.92}
\newcommand{\FinalKeenLag}{$-$0.64}
\newcommand{\FinalFirstLead}{+2.52}
\newcommand{\FinalFirstLag}{$-$0.70}
\newcommand{\FinalFinLead}{+8.44}
\newcommand{\FinalFinLag}{$-$0.19}
\newcommand{\FinalDktShift}{5.47}
\newcommand{\FinalFinShift}{6.17}
\newcommand{\FinalSeedMargins}{$-$0.85, $-$1.05 and +0.17}
\newcommand{\FinalAktSeedSd}{0.69}
\newcommand{\FinalPairsB}{$-$0.69 to $-$0.57}
\newcommand{\FinalPairsBefore}{+18.91 to +20.82}
\newcommand{\FinalOtherPublished}{86.06, 93.46, 82.65 and 81.62}
\newcommand{\FinalOtherRepaired}{83.84, 93.08, 80.99 and 80.35}
\newcommand{\FinalRepairedSpan}{71.89--72.14}
\newcommand{\FinalOriginalSpan}{77.72--93.23}
\newcommand{\FinalPublishedAbove}{10.0}
\newcommand{\FinalClA}{86.24}
\newcommand{\FinalClB}{93.23}
\newcommand{\DotRows}{1/release-based/92.49/71.93,2/paper-informed/88.12/71.95,3/paper budget/82.63/72.14,4/initial budget/77.72/72.02,6/release-based/86.11/83.84,7/paper-informed/85.45/83.71,8/paper budget/83.48/81.69,9/initial budget/80.59/78.78,11/Algebra/93.44/93.08,12/Bridge/83.27/80.99,13/NIPS34/86.79/80.35,15/README settings/89.40/80.77}
\newcommand{\DotPublished}{1/4/82.14,6/9/86.06,11/11/93.46,12/12/82.65,13/13/81.62,15/15/83.23}
\newcommand{\DotBaselines}{1/4/72.58,6/9/84.42,15/15/80.96}
\newcommand{\FinalCaseWrong}{98.79}
\newcommand{\FinalCaseRight}{98.37}
\newcommand{\FinalHduWrong}{99.93}
\newcommand{\FinalHduRight}{27.62}
\newcommand{\FinalDktWrong}{7.08}
\newcommand{\FinalDktRight}{98.42}
\newcommand{\FinalReuseWrong}{100.00}
\newcommand{\FinalReuseRight}{98.67}
\newcommand{\FinalFixedWrong}{1.13}
\newcommand{\FinalFixedRight}{99.71}
\newcommand{\FinalOofMargin}{+0.23}
\newcommand{\FinalPortNineFixed}{55.17}
\newcommand{\FinalPortNineOof}{72.40}
\newcommand{\FinalGapEd}{26.61--28.31}
\newcommand{\FinalGapAlg}{10.31--11.13}
\newcommand{\FinalGapAs}{5.63--6.76}
\newcommand{\FinalGapNips}{0.24--0.53}
\newcommand{\FinalGapBridge}{0.00--0.10}
\newcommand{\FinalLeftEd}{4.38--5.23}
\newcommand{\FinalLeftMax}{1.5}
\newcommand{\FinalSibOnly}{99.0--100.0}
\newcommand{\FinalDedup}{62.85--68.83}
\newcommand{\FinalEdFirst}{70.76--72.10}
\newcommand{\FinalEdLater}{56.06--57.29}
\newcommand{\FinalEdMean}{65.80--67.75}

\newcommand{\TierOneN}{24}

\newcommand{\TierTwoM}{0}

\newcommand{\repo}[1]{\texttt{#1}}

\makeatletter
\newcommand{\markpos}[1]{\zsavepos{#1-pos}\zlabel{#1-pg}}
\newcommand{\reportpos}[1]{\typeout{POS #1 page=\zref@extractdefault{#1-pg}{abspage}{0}
  x=\zref@extractdefault{#1-pos}{posx}{0} y=\zref@extractdefault{#1-pos}{posy}{0}}}
\AtEndDocument{\reportpos{appendixstart}\reportpos{endcounted}}
\makeatother

\begin{document}
\setlength{\emergencystretch}{1.5em}
\typeout{GEOM bsl=\the\baselineskip\space textheight=\the\textheight\space colwidth=\the\columnwidth}

\title{Reproducing Three Knowledge Tracing Models}

  \author{Haiwei Yu}
  \affiliation{\institution{Duke University}\city{Durham}\state{NC}\country{USA}}

\begin{abstract}
Offline AUC is informative only if a model cannot see the answer that it is asked to predict. We rerun three recent knowledge tracing (KT) models from released code, KeenKT, FINER and DenoiseKT, with sparseKT and AT-DKT as anchors from IR venues, and trace three routes by which an answer reaches its own prediction. \emph{Network:} two paths in KeenKT read the current and later answers. Retrained with both closed, KeenKT loses its lead over AKT on ASSISTments 2015 (9.32 points published, 19.92 in our runs, $-$0.64 after the repair) and on ASSISTments 2009; the maintainers have since closed both paths. \emph{Lookup:} FINER's precomputed lookup depends on the current answer. On its bundled data, FINER falls from 8.44 points above DKT to 0.19 below when retrained without this dependence, and its own case table shows the matching pattern on five of six datasets. \emph{Sibling rows:} on EdNet, scoring every concept row instead of each question once raises AUC by \StudyOldEd{} points, mostly because the rows repeat the answer. Directions reproduce more often than scores: \StudySame{} of \StudyGainN{} published gains match in direction, and five of eight score checks lie within one point (post hoc), one of them within two seed SDs. No paper states its protocol fully enough for an exact comparison. The three gains that changed sign under our tuning, DenoiseKT's on NIPS34, were published as at most 0.13 points. A prefix audit of untrained networks finds the network paths but not the cached lookup. We give one check per route, for KT and for recommenders with cached features.
\end{abstract}

\ccsdesc[500]{Applied computing~E-learning}
\ccsdesc[300]{General and reference~Evaluation}

\keywords{knowledge tracing, reproducibility, data leakage, offline evaluation, prefix invariance}

\begin{teaserfigure}
\centering
\begin{tikzpicture}[x=1mm,y=1mm,font=\footnotesize,
  cell/.style={draw=black!60, minimum height=5mm, inner sep=0pt, align=center},
  mech/.style={draw=black!60, rounded corners=1.2pt, fill=black!5, align=center, inner sep=1pt, minimum height=8mm, minimum width=42mm},
  pred/.style={draw=black!80, circle, inner sep=0pt, minimum size=6.5mm},
  ok/.style={-{Stealth[length=1.5mm]}, black!55},
  leak/.style={-{Stealth[length=1.5mm]}, red!70!black, semithick},
  bar/.style={red!70!black, line width=1.8pt},
  note/.style={anchor=north west, align=left, text width=57mm, inner sep=0pt}]
\begin{scope}
\node[anchor=west, inner sep=0pt] at (0,20.5) {\textbf{(a) Network: KeenKT}};
\node[cell, minimum width=7.4mm] (a1) at (3.7,0) {$r_1$};
\node at (10.3,0) {$\cdots$};
\node[cell, minimum width=7.4mm] (a2) at (16.9,0) {$r_{t-1}$};
\node[cell, minimum width=7.4mm, draw=red!70!black] (a3) at (25.3,0) {$r_t$};
\node[cell, minimum width=7.4mm, draw=red!70!black] (a4) at (33.7,0) {$r_{t+1}$};
\node at (40.3,0) {$\cdots$};
\node[mech] (am) at (21,12.5) {gate: mean over all positions\\first attention row: all positions};
\node[pred] (ap) at (52,12.5) {$\hat p_t$};
\draw[ok] (a1.north) -- (a1.north |- am.south);
\draw[ok] (a2.north) -- (a2.north |- am.south);
\draw[leak] (a3.north) -- (a3.north |- am.south);
\draw[leak] (a4.north) -- (a4.north |- am.south);
\draw[bar] (23.5,5.4) -- (35.5,5.4);
\draw[leak] (am) -- (ap);
\node[note] at (0,-5) {Cut: causal gate, first row set to zero.\\Lead over AKT on ASSISTments 2015:\\\textbf{\FinalKeenLead{}\,$\rightarrow$\,\FinalKeenLag{}} (published +9.32)};
\end{scope}
\begin{scope}[shift={(60,0)}]
\node[anchor=west, inner sep=0pt] at (0,20.5) {\textbf{(b) Lookup: FINER}};
\node[cell, minimum width=12.5mm] (b1) at (6.25,0) {$q$, right};
\node[cell, minimum width=12.5mm] (b2) at (20.5,0) {$q$, right};
\node[cell, minimum width=12.5mm, draw=red!70!black] (b3) at (34.75,0) {$q$, $r_t$};
\node[mech] (bm) at (21,12.5) {same item and answer three times?\\yes: reuse trend; no: look it up};
\node[pred] (bp) at (52,12.5) {$\hat p_t$};
\draw[ok] (b1.north) -- (b1.north |- bm.south);
\draw[ok] (b2.north) -- (b2.north |- bm.south);
\draw[leak] (b3.north) -- (b3.north |- bm.south);
\draw[bar] (32.25,5.4) -- (37.25,5.4);
\draw[leak] (bm) -- (bp);
\node[note] at (0,-5) {Cut: no reuse, trends recomputed.\\Lead over DKT on ASSISTments 2009:\\\textbf{\FinalFinLead{}\,$\rightarrow$\,\FinalFinLag{}} (published +7.74)};
\end{scope}
\begin{scope}[shift={(120,0)}]
\node[anchor=west, inner sep=0pt] at (0,20.5) {\textbf{(c) Sibling rows: pyKT data}};
\node[cell, minimum width=20mm, draw=red!70!black] (c1) at (10,0) {$q$, concept A, $r_t$};
\node[cell, minimum width=20mm] (c2) at (32,0) {$q$, concept B, ?};
\node[mech] (cm) at (21,12.5) {history of the second row\\already contains $r_t$};
\node[pred] (cp) at (52,12.5) {$\hat p_t$};
\draw[leak] (c1.north) -- (c1.north |- cm.south);
\draw[ok] (c2.north) -- (c2.north |- cm.south);
\draw[leak] (cm) -- (cp);
\draw[bar] (45.2,10) -- (45.2,15);
\node[note] at (0,-5) {Cut: rows after the first are not scored.\\Concept minus question AUC on EdNet:\\\textbf{\StudyOldEd{}\,$\rightarrow$\,\FinalLeftEd}};
\end{scope}
\end{tikzpicture}
\caption{Three routes (red) from the answer $r_t$ to its own scored prediction $\hat p_t$, where we cut each route (red bar), and AUC points before and after the cut. Models are retrained in (a) and (b) and rescored in (c). The routes are those of the released code; Section~\ref{sec:rq2} gives the evidence on the published experiments.}
\Description{Three diagrams. In KeenKT, the current and later answers enter a gate and the first attention row. In FINER, the current answer decides whether a stored trend is reused. In pyKT data, the first row of an attempt puts the answer into the history of the second row.}
\label{fig:routes}
\end{teaserfigure}
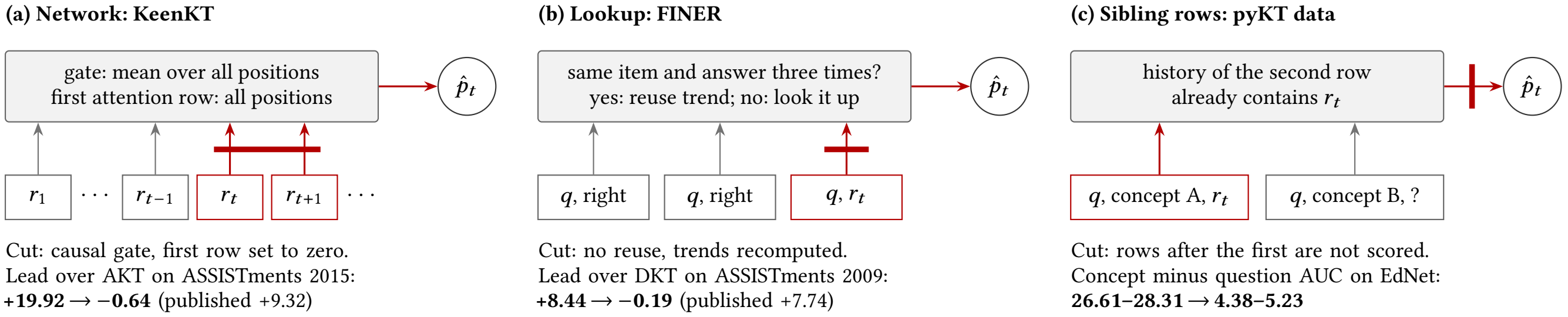

\maketitle
\typeout{PAPER bottom=\the\dimexpr\paperheight-1in-\voffset-\topmargin-\headheight-\headsep-\textheight\relax}
\typeout{PAPER bsl=\the\baselineskip, height=\the\textheight, width=\the\columnwidth}

\section{Introduction}
Knowledge tracing (KT) predicts whether a learner will answer the next question correctly from the learner's earlier answers \cite{piech2015dkt}. Like sequential recommendation, it scores the next event of an interaction log, and new models are compared by offline AUC in shared toolkits such as pyKT \cite{liu2022pykt}. KT is also an IR topic: ten of the \StudyAuditedN{} pyKT models that we audit were published at SIGIR, CIKM, WWW or KDD, including IEKT, DIMKT, DTransformer and AT-DKT \cite{iekt2021,dimkt2022,dtransformer2023,atdkt2023}, and all of them run on the toolkit's data format and scorer. The published leads that we examine range from \StudyPublishedQ{} points (DenoiseKT over QIKT on NIPS34 \cite{denoisekt2025}) to 9.32 points (KeenKT over AKT on ASSISTments 2015 (AS2015) \cite{keenkt2026}). Such a lead has meaning only if no model can see the answer that it is asked to predict.

In released code, that answer can reach the prediction by three routes (Figure~\ref{fig:routes}). It can enter the network through a layer that reads the current or later answers. It can decide a lookup that is built before the forward pass. It can also already be in the input, because pyKT turns an attempt at a question with several concepts into several rows that repeat the same answer. None of these routes is specific to education: a recommender whose co-occurrence table was built from logs that contain the target click would have the second route (a hypothetical case, Section~\ref{sec:check}). Temporal splits can change recommender rankings \cite{ji2023leakage,timetosplit2025}, and even with a fixed split, features unavailable at prediction time can compromise a replication \cite{kapoor2023leakage}.

We reproduce three recent models with public code, each of which reports a gain over an established baseline: KeenKT (AAAI 2026) over AKT, FINER (a 2025 preprint) \cite{liu2025finer} over DKT, and DenoiseKT (IJCAI 2025) over QIKT. KeenKT and FINER offer two different routes, the network and a lookup. DenoiseKT's published leads over QIKT, AKT and simpleKT on NIPS34 are at most 0.13 points, so it tests whether a small gain keeps its direction when settings change. As anchors from IR venues we add sparseKT (SIGIR 2023) \cite{huang2023sparsekt} and AT-DKT (WWW 2023) \cite{atdkt2023}, which ship with pyKT and cite its evaluation protocol.

Parts of this picture are known. A repository issue reported KeenKT's gate; the maintainers confirmed it and updated the code on 24 December 2026, after our experiments \cite{keenktissue4}. CaRe-KT mentions an unspecified leak in FINER \cite{mohammadi2026carekt}, and repeated answers are known to inflate concept-level AUC (Section~\ref{sec:bg}). This paper adds:
\begin{itemize}
\item a second path in KeenKT, its first attention row, which the maintainers' update also closes, and the effect of retraining with both paths closed;
\item the answer-dependent branch in FINER's released code, the effect of removing it, and a matching pattern in FINER's own published case table;
\item the inflation from sibling rows on five datasets, separated from the gap that remains when siblings are not scored;
\item the reach of a prefix audit of untrained networks on planted faults, known paths and \StudyAuditedN{} pyKT implementations.
\end{itemize}

We answer four questions in turn. \emph{Do the published results reproduce} (Section~\ref{sec:rq1})? Most gain directions do. Five of the eight score checks lie within one point (post hoc); the three larger misses concern two published scores, KeenKT's on AS2015 and FINER's. \emph{Do the leads survive when the routes are closed} (Section~\ref{sec:rq2})? KeenKT's lead over AKT on ASSISTments 2009 (AS2009) and AS2015 and FINER's over DKT on its bundled data do not. \emph{Can a prefix audit find the routes} (Section~\ref{sec:rq3})? The network routes, but not the cached lookup. \emph{What do sibling rows change} (Section~\ref{sec:rq4})? On EdNet they account for most of the gap between concept and question scoring. Section~\ref{sec:check} turns the answers into a checklist, also for recommender evaluation. The verdict rules are internal and dated (Section~\ref{sec:plan}); later analyses are marked post hoc.

\section{Background and Related Work}\label{sec:bg}
\paragraph{KT under the pyKT protocol}
pyKT holds out a fixed set of test learners, divides the others into five training/validation folds and cuts each learner's history into sequences of up to 200 interactions \cite{liu2022pykt}. Plain AUC scores each interaction given the earlier part of its sequence; window AUC slides the history to each target.

Datasets tag each question with one or more knowledge concepts. A concept-level model receives one row per concept, so an attempt at a question with two concepts gives two rows with the same answer. Every row after the first is a \emph{sibling}: when it is scored, its history already contains the answer. Question-level scoring gives one score per attempt. For models that score concepts, it averages the component scores computed from the history before the attempt; we call this the \emph{late mean} \cite{liu2022pykt}.

We use ASSISTments 2009, 2015 and 2017 (AS2009, AS2015, AS2017) \cite{feng2009assistments}, Algebra 2005 and Bridge 2006 from the KDD Cup 2010 (Algebra, Bridge) \cite{stamper2010kddcup}, NIPS34 \cite{wang2020eedi} and EdNet \cite{choi2020ednet}.

\paragraph{Answer-reading paths in KT evaluation}
Wilson et al.\ and Xiong et al.\ showed how duplicating answers inflates concept-level scores \cite{wilson2016,xiong2016}. The pyKT study quantified the inflation, introduced question-level evaluation and reported future-answer use in ATKT \cite{liu2022pykt}. Badran and Preisach mask input labels \cite{badran2025}. Kim and Kim found misordered interactions and future access in Code-DKT; correcting the pipeline and tuning the models reduced or reversed its advantage \cite{kimkim2026codedkt}. Pel\'anek discusses further sources of evaluation variation \cite{pelanek2018details}.

\paragraph{Prefix audits}
A prefix audit edits parts of the input and checks which predictions change. Changing later tokens can expose future access in sequence models \cite{kim2026prefix,liuwu2026prefix}. In KT, the current token can itself contain the target, so we test this input separately and repeat the checks with cached features rebuilt.

\paragraph{Reproducibility of recommenders}
Of 18 neural recommenders, only 7 could be reproduced with reasonable effort \cite{dacrema2019}, and every intent-aware model in a later study was outperformed by at least one traditional model \cite{shehzad2025}. We look at a different failure: an answer that reaches its own prediction.

\section{Reproduced Models and Settings}\label{sec:models}\label{sec:rerun}
\paragraph{Common protocol}
The main comparisons use pyKT's fixed test learners and three seeds for each of the five folds, hence 15 fits per model and dataset. We report area under the ROC curve (AUC) in points ($100\times$AUC). AS2009 matches pyKT's reported counts (17,737 questions, 123 concepts, at most four per question). EdNet matches DenoiseKT's 597,042 interactions, 4,999 learners, 11,901 questions and 188 concepts (counts only; the learners may differ).

\paragraph{KeenKT}
KeenKT \cite{keenkt2026} reports AUCs of 86.06 on AS2009 and 82.14 on AS2015, 1.32 and 9.32 points above AKT. Its released network has two paths to the current and later answers. The first is a squeeze-and-excitation gate that rescales every position by a mean over the whole sequence \cite{keenktissue4},
\[
x_t \leftarrow x_t\odot g\Bigl(\tfrac1L\textstyle\sum_{i=1}^{L}x_i\Bigr),
\]
where the $x_i$ depend on the answers and $g$ is a two-layer network with sigmoid output. The second is the first row of strictly past attention. The first position has nothing earlier to attend to, and with every key masked the softmax averages over the whole sequence.

We compare three versions. The \emph{original} is the released network. The \emph{gate-only repair} replaces the mean over the sequence by the running mean $\tfrac1t\sum_{i\le t}x_i$. The \emph{joint repair} also sets the first output of strictly past attention to zero, as AKT does \cite{ghosh2020akt}. The \emph{retraining effect} is the AUC of the original minus that of the joint repair when both are trained and tuned separately. The \emph{input-edit effect} keeps the trained weights and compares normal scoring with scoring after the current answer and everything later are zeroed and masked. This edit also changes the batch layout and the gate's mean; a separate probe flips the current answer alone.

We train two main recipes. The \emph{release-based recipe} adapts the released code, and the \emph{paper-informed recipe} uses settings informed by the paper. Both select the learning rate from \StudyGridK{} for each version and dataset by fold-\StudyFoldZero{} validation AUC at seed \StudyKVal{}, and are evaluated with seeds 42, 1 and 2, which includes the selection fit. An \emph{extended release preset} covers Algebra, Bridge and NIPS34. Two earlier budgets, the \emph{initial budget} and the \emph{paper budget}, ran without contrastive learning and its diffusion term. We score concept rows, because the paper leaves its scoring unit open and the released driver reports no test AUC. Our AKT scored this way on AS2009 (84.42) is close to the AKT score in KeenKT's paper (84.74), whereas AKT's question-level score is 78.24 (Table~\ref{tab:unit}). On AS2015 the concept also serves as the question, so the two units coincide. Three fits of the original stopped on an invalid probability; each ended normally when the same command was run again.

\paragraph{FINER}
FINER \cite{liu2025finer} feeds the network with performance trends that it retrieves from a trie of item--answer sequences before training and testing. A branch in the released lookup reuses the previous trend when the same item--answer code occurs three times in a row. If the last three items coincide and the first two answers agree, the current answer therefore decides whether the trend is reused (Figure~\ref{fig:routes}b). We compare the released behaviour (\emph{reuse}) with its removal (\emph{no reuse}). FINER's Table~I reports \StudyTableI{} for FINER and \StudyRefDKT{} for DKT on Assist09, its name for AS2009.

Our main runs use FINER's bundled AS2009 data (4,151 learners, 110 skills, 325,637 records, five folds with one shared test file), its README settings and its DKT pipeline. The file holds one record per skill: in the copy with question IDs released with AKT \cite{ghosh2020akt}, 15.8\% of the test records repeat the previous question and answer under another skill (post hoc). All FINER and DKT runs share these sibling rows. The README learning rate of 0.01 exceeds the paper's maximum of \RevFinLimit{}, and the paper does not list its fold memberships. An exploratory port to pyKT question IDs covers AS2009 and AS2017. The paper describes a trie over all students, whereas the release builds it from the training rows, so a training learner can retrieve their own answers. In the \emph{out-of-fold} variants, the trends of each training fold come from a trie built on the other training folds. Validation and test always use the full training trie. All our FINER runs share a guard for trends with zero frequency, which covers 4.3 to 5.4\% of the entries on the bundled data and was not ablated.

\paragraph{DenoiseKT}
DenoiseKT \cite{denoisekt2025} reports question AUCs of 78.98, 80.46 and 73.53 on AS2009, NIPS34 and EdNet. It describes Bayesian tuning for every method, including QIKT, AKT and simpleKT. We tune DenoiseKT and run the baselines at their defaults, so our comparison checks directions under these settings. \emph{Our tuning} selects learning rate and dropout by fold-\StudyFoldZero{} validation AUC at seed \StudyBseed{} from \StudyDgrid{} crossed with \StudyDdrop{}. We specified two further configurations after the primary results: the \emph{released settings}, which transfer the per-fold values shipped with the code, and a \emph{restricted grid} whose dropout starts at the published minimum of \StudyPaperDrop{}. We used these grids instead of the published search, and no configuration was chosen by test score.

QIKT and DenoiseKT score questions directly; AKT and simpleKT use late means. Score checks use window AUC, following a pyKT collaborator's reply in issue \#\RevIssue{}; gains use plain AUC.

\paragraph{IR anchors}
sparseKT reports gains over SAKT on AS2015 and NIPS34, and AT-DKT reports gains over DKT on Algebra, Bridge and NIPS34. Anchors and baselines run with default settings and late means. For sparseKT we average the gains of its soft (ratio \StudySoft) and top-$K$ ($K=\StudyTopK$) variants. AT-DKT uses both auxiliary tasks and these defaults, not the paper's per-fold Bayesian search \cite{atdkt2023}; the paper leaves the construction of its training inputs open.

\paragraph{Environment}
Training used Python 3.12.16, PyTorch 2.11.0, CUDA 12.8 and pyKT 0.0.38 (commit \texttt{ccbaf37}). The 2,154 GPU runs, failed ones included, took 885.2 task hours.

\paragraph{Analysis plan}\label{sec:plan}
Two rules decide RQ1. A published \emph{score} is reproduced if it lies within two seed standard deviations (SDs) of our mean. The direction of a published \emph{gain} is reproduced if our paired gain has the same sign and its 95\% learner-bootstrap interval excludes zero. These labels describe agreement with our runs under a named configuration. A stricter publication tier, added on 13 December after the score checks were read (Appendix~\ref{sec:rules}), also requires unit, metric and protocol to be verified as comparable. We recorded the base rules internally on 10 December 2026, before final scoring, and dated every amendment. Appendix~\ref{app:plan} lists the rules that followed partial results, and Table~\ref{tab:rules} all rules.

\section{The Prefix Audit}\label{sec:audit}
The audit asks whether a prediction changes when an input changes that it must not use. At a random position $u$ of a test sequence, we compare the predictions before and after each edit in Table~\ref{tab:edits}.

\begin{table}[t]
\caption{The six edits of the prefix audit at position $u$.}
\label{tab:edits}
\small
\setlength{\tabcolsep}{4pt}
\begin{tabular}{@{}lll@{}}
\toprule
& Edit & Prediction checked \\
\midrule
(a) & Flip later answers & unchanged through $u$ \\
(b) & Flip the answer at $u$ & unchanged at $u$ \\
(c) & Flip earlier answers & changed at $u$ \\
(d) & Replace later question and concept IDs & unchanged through $u$ \\
(e) & Zero and mask everything after $u$ & unchanged through $u$ \\
(f) & Edit other sequences of the batch & recorded separately \\
\bottomrule
\end{tabular}
\end{table}

\paragraph{Pass rule}
A model passes if edit (c) moves a prediction by more than $10^{-6}$ and no other prefix edit moves one by $10^{-6}$ or more, in all six conditions (three seeds, each as built and with zero-initialised parameters randomised). Edit (c) guards against a constant predictor. Edit (d) matters because later IDs can reveal an outcome if it determines the next question. Edit (f) does not affect passing.

\paragraph{Setting and reach}
We audit untrained models in evaluation mode on 20 test batches of 16 sequences from AS2009 and NIPS34, with three random positions per sequence. To measure what the audit can detect, we plant faults in eight backbones \cite{ghosh2020akt,liu2023simplekt,huang2023sparsekt,piech2015dkt,sakt2019,dtransformer2023,iekt2021,qikt2023}. Five faults act in the network (the current label, the next step, a future mean, a sequence mean and an off-by-one index), and one places the answer in a cached table. Six controls contain a known path: AKT and simpleKT with shifted attention, a bidirectional DKT, and KeenKT with both paths or with either one repaired. A cached feature can already contain the answer, and editing the network's input does not change it. For FINER we therefore run the audit with cached and with recomputed trends.

\section{Results}\label{sec:results}
\subsection{Do the published results reproduce? (RQ1)}\label{sec:rq1}
Most gain directions match. Five of the eight score checks lie within one point (post hoc), one of them inside our seed band (Tables~\ref{tab:scores} and~\ref{tab:gains}). The three larger misses, \FinalLargeMisses{} points, concern two published scores: KeenKT's on AS2015, under both recipes, and FINER's. Both models have a path to the answer (Section~\ref{sec:rq2}).

\begin{table}[t]
\caption{Published scores against ours, in AUC points. \emph{Ours} is the mean over five folds and three seeds, with the seed SD in parentheses. \emph{In band}: the published value lies within two seed SDs of our mean. The first eight rows are the registered checks; the last three were specified after the primary results.}
\label{tab:scores}
\small
\setlength{\tabcolsep}{5pt}
\begin{tabular}{@{}lcccc@{}}
\toprule
Data & Published & Ours (SD) & Difference & In band \\
\midrule
\multicolumn{5}{@{}l}{\emph{KeenKT, release-based recipe}}\\
\RowScoreA
\RowScoreB
\multicolumn{5}{@{}l}{\emph{KeenKT, paper-informed recipe}}\\
\RowScoreC
\RowScoreD
\multicolumn{5}{@{}l}{\emph{FINER on its bundled data, README settings}}\\
\RowScoreE
\multicolumn{5}{@{}l}{\emph{DenoiseKT, our tuning, window AUC}}\\
\RowScoreF
\RowScoreG
\RowScoreH
\midrule
\multicolumn{5}{@{}l}{\emph{DenoiseKT, released settings, window AUC (not counted)}}\\
\RowScoreI
\RowScoreJ
\RowScoreK
\bottomrule
\end{tabular}
\end{table}

\paragraph{Scores}
The one check inside the band is KeenKT's release-based recipe on AS2009, that is, the released network with both paths to the answer open. By model, this is 1 of 4 for KeenKT, 0 of 1 for FINER and 0 of 3 for DenoiseKT. The band, set by our training seeds, is narrow for stable models: DenoiseKT differs from the published scores by \FinalDenMiss{} points and falls outside because its seed SDs are below 0.1. It is wide for KeenKT on AS2015 (\FinalKeenHalf{} points to each side) and still excludes the published 82.14, as does the range of 84.48 to 95.28 over 30 executions.

FINER's difference is largely shared with its baseline. Local DKT is \FinalDktShift{} points above its published value and local FINER \FinalFinShift{}. The natural reading is a different split or scoring unit: the published DKT, DKVMN and SAKT scores (75.49, 74.75 and 72.45) lie within 0.08 points of pyKT's question-level values \cite{liu2022pykt}, whereas the bundled file has one record per skill (post hoc). FINER's paper also gives two values for this score: \StudyTableI{} in its Tables~I and~IV, which we use, and \StudyScaleTxt{} in its scalability text, which is inside our band (post hoc).

\begin{table}[t]
\caption{Published gains against our paired gains, in AUC points (plain AUC, 95\% learner-bootstrap intervals). For sparseKT, the preprint's gain follows in parentheses. $^{*}$Rescored under a registered erratum (Appendix~\ref{app:plan}). $^{\S}$Sign varies across seed pairs (\StudyDlo{} to \StudyDhi).}
\label{tab:gains}
\small
\setlength{\tabcolsep}{5pt}
\begin{tabular}{@{}lccc@{}}
\toprule
Data & Published & Ours [95\% CI] & Same direction \\
\midrule
\multicolumn{4}{@{}l}{\emph{KeenKT as released, over AKT}}\\
\RowGainA
\RowGainB
\multicolumn{4}{@{}l}{\emph{sparseKT over SAKT}}\\
\RowGainC
\RowGainD
\multicolumn{4}{@{}l}{\emph{AT-DKT over DKT}}\\
\RowGainE
\RowGainF
\RowGainG
\multicolumn{4}{@{}l}{\emph{DenoiseKT, our tuning, over QIKT}}\\
\RowGainH
\RowGainI
\RowGainJ
\multicolumn{4}{@{}l}{\emph{DenoiseKT, our tuning, over AKT}}\\
\RowGainK
\RowGainL
\RowGainM
\multicolumn{4}{@{}l}{\emph{DenoiseKT, our tuning, over simpleKT}}\\
\RowGainN
\RowGainO
\RowGainP
\bottomrule
\end{tabular}
\end{table}

\paragraph{DenoiseKT with released settings}
With the released per-fold settings, specified after the primary results, all three published DenoiseKT scores fall inside the window-AUC band (78.91, 80.39 and 73.43 against 78.98, 80.46 and 73.53), but not on plain AUC (\FinalPlainReleased). The registered labels refer to our own tuning. The two configurations differ in several hyperparameters, batch size and seeds. The restricted grid lies outside the band on both metrics.

\paragraph{Gains}
The \StudySame{} matches split into 5 of 5 for the IR anchors, 6 of 9 for DenoiseKT and 2 of 2 for KeenKT as released (0 of 2 after repair, Section~\ref{sec:rq2}). DenoiseKT's three reversals are on NIPS34, where its published leads are smallest: 0.02, 0.13 and 0.11 points, against a seed SD of 0.046. They share one configuration and its DenoiseKT fits, so they are not independent. On window AUC the three gaps are negative too ($-$0.21, $-$0.24 and $-$0.17, point estimates). Under the released settings they are positive (\FinalReleasedNips{} points, unpaired, post hoc), so the direction there depends on the configuration.

Matching signs do not imply matching sizes. On AS2015, sparseKT gains \StudyIrMean{} points over SAKT, against \StudyIrConference{} in the conference paper and \StudyIrPreprint{} in the preprint. Most of this difference lies in sparseKT itself, whose two variants score \FinalAnchorVariants{} points below their conference values, whereas SAKT scores \FinalAnchorSakt{} below (Table~\ref{tab:anchors}). On the other datasets, anchors and baselines score \FinalAnchorRest{} points below the conference values. All use default settings, so tuning and other differences are not separated.

\begin{table*}[t]
\caption{Leads before and after the routes are closed, in AUC points with 95\% learner-bootstrap intervals. KeenKT: release-based recipe, original against joint repair, with default AKT. FINER: its bundled data, reuse against no reuse. All versions are trained separately. $^{\S}$Sign depends on the AKT seed (post hoc). $^{\ddagger}$No learner interval was computed; $-$0.19 is within three DKT seed SDs.}
\label{tab:repair}
\small
\setlength{\tabcolsep}{4.5pt}
\begin{tabular}{@{}lcccccccc@{}}
\toprule
& \multicolumn{3}{c}{Published} & \multicolumn{3}{c}{Our run, as released} & \multicolumn{2}{c}{Our run, repaired} \\
\cmidrule(lr){2-4}\cmidrule(lr){5-7}\cmidrule(l){8-9}
Model and baseline & Model & Baseline & Lead & Model & Baseline & Lead [95\% CI] & Model & Lead [95\% CI] \\
\midrule
\RowRepairA
\RowRepairB
\RowRepairC
\RowRepairD
\bottomrule
\end{tabular}
\end{table*}

\paragraph{Published protocol and reruns}
For each of the \TierOneN{} comparisons, eight checks of six scores and 16 gains, the papers and releases leave parts of the protocol open, such as the test learners and the scoring unit, and our settings differ in others (Table~\ref{tab:protocol}). None therefore enters the publication tier; this reflects missing information, not failed reproductions. Rerunning the available fits with the same command and seed changed no registered label; among the gains, only KeenKT's two were rerun (25 of 30 fits each).

Directions mostly reproduce, and the largest score differences lie in KeenKT and FINER.

\subsection{Do the leads survive when the routes are closed? (RQ2)}\label{sec:rq2}
A reproduced direction can still rest on a route to the answer. With the routes closed, KeenKT loses its lead over AKT on AS2009 and AS2015, and FINER its lead over DKT on its bundled data (Table~\ref{tab:repair}).

\paragraph{KeenKT: two paths}
Repairing the reported gate alone leaves the second path open. With the gate-only repair, edits (a) and (b) still move predictions in all six audit conditions on both datasets, and in trained models flipping the current answer moved predictions by up to \PrintInitialA{} on AS2009 and \PrintInitialB{} on AS2015 (initial budget). With both paths closed, all \KeenProofCountA{} validation runs per dataset pass both edits. In every release-based fit, flipping the current answer moved some test prediction by at least 0.918 before the repair and by less than \KeenProofTol{} after it.

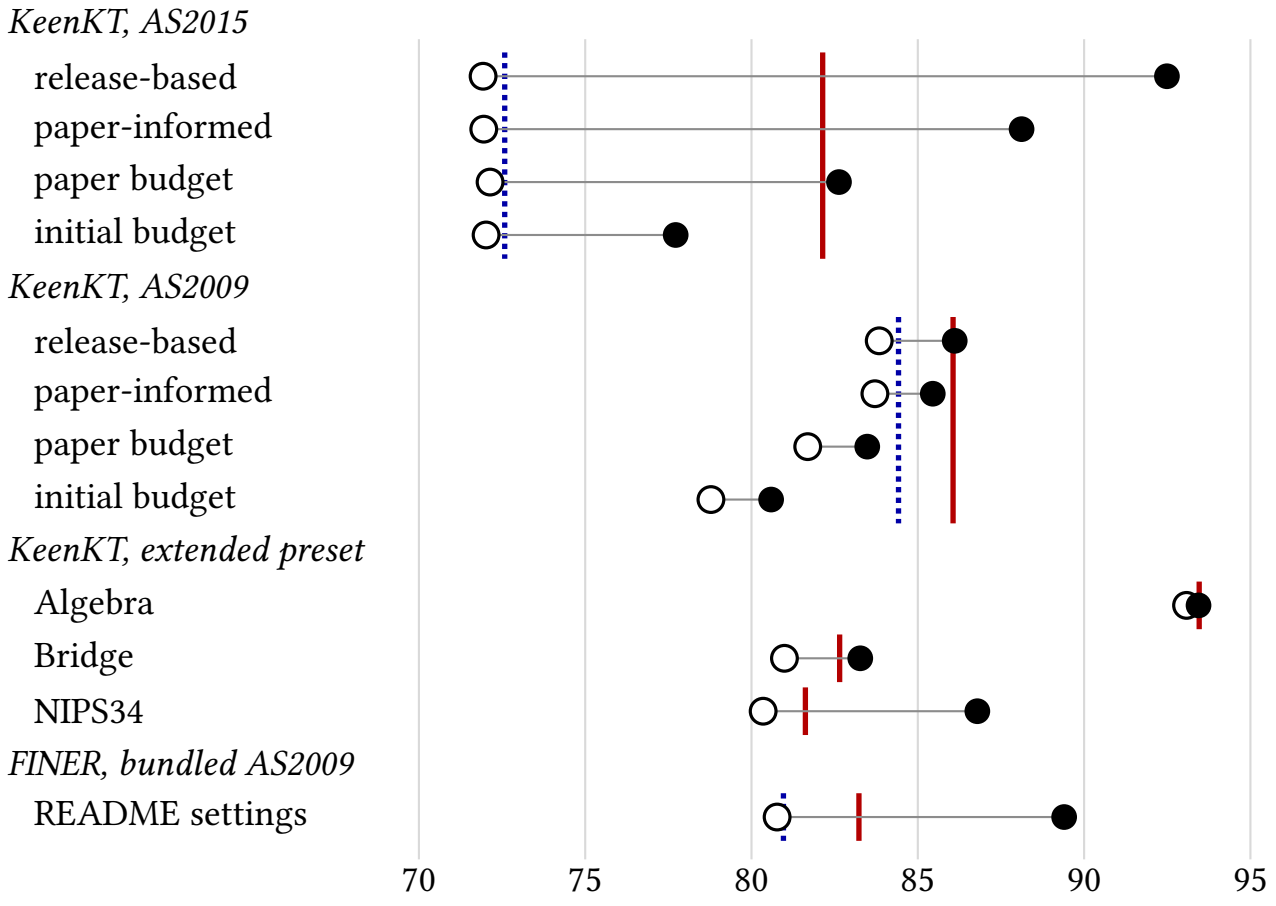
\begin{figure}[t]
\centering
\begin{tikzpicture}[x=2.2mm,y=-3.5mm,font=\footnotesize]
\foreach \v in {70,75,80,85,90,95} {\draw[black!15] (\v,0.3) -- (\v,15.8); \node[anchor=north, inner sep=1.5pt] at (\v,15.8) {\v};}
\foreach \y/\lab in {0/{KeenKT, AS2015},5/{KeenKT, AS2009},10/{KeenKT, extended preset},14/{FINER, bundled AS2009}}
  \node[anchor=west, inner sep=0pt, fill=white] at (57.6,\y) {\emph{\lab}};
\foreach \a/\b/\v in \DotBaselines {\draw[blue!65!black, densely dotted, line width=1pt] (\v,\a-0.45) -- (\v,\b+0.45);}
\foreach \a/\b/\v in \DotPublished {\draw[red!70!black, line width=1pt] (\v,\a-0.45) -- (\v,\b+0.45);}
\foreach \y/\lab/\o/\f in \DotRows {
  \node[anchor=west, inner sep=0pt] at (58.4,\y) {\lab};
  \draw[black!45] (\f,\y) -- (\o,\y);
  \draw[fill=white, semithick] (\f,\y) circle[radius=0.85mm];
  \fill[black] (\o,\y) circle[radius=0.85mm];}
\end{tikzpicture}
\caption{AUC points as released (filled) and with the routes closed (open), against the published score (red line) and our run of the baseline (blue dots; AKT for KeenKT, DKT for FINER). With the routes closed, KeenKT on AS2015 and FINER fall just below their baselines. Means over five folds and three seeds; comparison with published scores post hoc.}
\Description{Dot plot with one row per configuration. On ASSISTments 2015, the released KeenKT scores between 77.7 and 92.5 and the repaired one between 71.9 and 72.1 in every recipe, next to AKT at 72.6; the published score is 82.1. FINER falls from 89.4 to 80.8, next to DKT at 81.0.}
\label{fig:dots}
\end{figure}

\paragraph{KeenKT: effect on AUC}
Retraining with both paths closed lowers AUC by \StudyKlossA{} points on AS2009 and \StudyKlossB{} on AS2015 in the release-based recipe (Figure~\ref{fig:dots}; intervals in Table~\ref{tab:keen}). On AS2015 the repair selected a lower learning rate than the original; with the paper-informed recipe, where both use $10^{-3}$, the effect is \PrintCommon{} points. In every recipe the repaired model lands at the same AS2015 level, close to AKT, while the score of the original varies widely.

The gate-only repair was trained only under the initial budget, where it reaches nearly the same AUC as the joint repair (\StudyGateA{} and \StudyBothA{} on AS2009, \StudyGateB{} and \StudyBothB{} on AS2015); under the main recipes the share of each path is open. The input edit lowers the AUC of the trained original by \StudyKeditA{} and \StudyKeditB{} points. Both values meet the registered criterion for ``reads future answers'', although the edit does not isolate them (Section~\ref{sec:models}).

\paragraph{KeenKT: lead over AKT}
With rates selected separately and AKT at its defaults, the AS2015 lead of \StudyLeadB{} points becomes a deficit (\StudyLagB). The nine pairs of training seeds give \FinalPairsBefore{} points before the repair and \FinalPairsB{} after it (post hoc), and retuning both models on validation data leaves \StudyRtB{}. On AS2009 the lead disappears too. The registered label is again ``below AKT'', and the sign of the gap depends on the AKT seed: all five fold means are negative, while by seed the repaired margins are \FinalSeedMargins{}, and AKT's seed SD is \FinalAktSeedSd{} (post hoc). AS2009 also has sibling rows, which still carry the answer after the repair. On the first concept of each attempt, the margin is \FinalFirstLead{} before and \FinalFirstLag{} after the repair (descriptive). In unpaired comparisons with one AKT seed (all concept rows), the repaired model stays ahead on Algebra by 1.03 points (2.47 without siblings) but not on Bridge ($-$0.45) or NIPS34 ($-$0.12) (post hoc).

\paragraph{KeenKT: the published scores}
The published AS2015 score of 82.14 lies \FinalPublishedAbove{} points above the best of our six fully repaired configurations (\FinalRepairedSpan) and inside the range of the unrepaired ones (\FinalOriginalSpan), while our AKT is within 0.25 points of its published value. On AS2009, Algebra, Bridge and NIPS34, too, the published scores (\FinalOtherPublished) exceed those of the repaired model (\FinalOtherRepaired). The unrepaired configuration closest to the published AS2015 score, the paper budget, reaches 82.63 and loses 10.49 points when repaired. These comparisons are post hoc; whether the published experiments used these paths is unknown.

\paragraph{KeenKT: the maintainers' update}
On 24 December 2026, after our experiments, KeenKT's maintainers confirmed the gate problem and updated the release (commit \texttt{49ca058}) \cite{keenktissue4}. By our reading, the new code makes, among other changes, the two of our joint repair: the gate uses a running mean, and the first attention row is set to zero. It also gives all concepts of an attempt a history that ends before it, which closes the sibling route. The update reports no new scores, and we have not run it; our results concern the earlier release.

\paragraph{FINER: an answer-dependent lookup}
FINER's lookup can depend on the answer that it helps to predict. On the bundled data, the current answer decides whether the trend is reused at \StudyFinExPct\% of the test positions, and reuse fires at \StudyFinConditional\% of these. Flipping the current answer changed the prediction at \StudyProbeEx\% of the exposed positions on average and at none of the others.

Without reuse, FINER's margin over DKT falls from \FinalFinLead{} to \FinalFinLag{} points, within three seed SDs of DKT (Table~\ref{tab:finer}). The loss is \StudyHistGap{} points with the README settings and \PrintCodeGap{} with the settings in FINER's code (one seed). One fold retrained with our public adapter gives \FinerCheckGap{} points (\FinerCheckCoverage{}\% sequence interval \FinerCheckLow{} to \FinerCheckHigh{}, post hoc). CaRe-KT corrects a label leak in FINER that it does not describe, and reports 79.31 on another split \cite{mohammadi2026carekt}.

\begin{table}[t]
\caption{Accuracy (\%) on the third attempt at the same item after two correct answers, on AS2009. Published values: FINER's Table~III. Our values: FINER's bundled data, one fold and one seed (post hoc). The 110 item types, called questions by FINER, appear to be skills of the bundled data.}
\label{tab:cases}
\small
\setlength{\tabcolsep}{8pt}
\begin{tabular}{@{}lcc@{}}
\toprule
& Third attempt wrong & Third attempt right \\
\midrule
\multicolumn{3}{@{}l}{\emph{Published \cite{liu2025finer}}}\\
\RowCaseA
\RowCaseB
\RowCaseC
\multicolumn{3}{@{}l}{\emph{Ours}}\\
\RowCaseD
\RowCaseE
\bottomrule
\end{tabular}
\end{table}

\paragraph{FINER: its own case table}
FINER's own Table~III shows the pattern this branch produces (Table~\ref{tab:cases}). On Assist09, after two correct answers to the same item, FINER's accuracy on the third attempt is \FinalCaseWrong\% when that attempt is wrong and \FinalCaseRight\% when it is right, against \FinalDktWrong\% and \FinalDktRight\% for DKT. Our fit with reuse gives \FinalReuseWrong\% and \FinalReuseRight\%, and our fit without it gives \FinalFixedWrong\% and \FinalFixedRight\%. A model that cannot see the current answer has little chance of scoring high in both columns, so we read this as strong evidence, though not proof, that the current answer also reached the published predictions, through this branch or another route. The pattern also appears on Assist12, Assist15, Algebra08 and Junyi, where both values are at least 98\%, but not on HDUOJ (\FinalHduWrong\% and \FinalHduRight\%).

\paragraph{FINER: out-of-fold lookup}
Removing reuse leaves a second weakness: in training, learners retrieve their own later answers (self-retrieval). Out-of-fold lookup avoids this and raises AUC without reuse from \StudyBundleOld{} to \StudyBundleNew{} on the bundled data and from \StudyPortA{} to \StudyPortB{} in the AS2017 port (Table~\ref{tab:finer}). In the AS2009 port, no question occurs three times in a row at the test positions, so reuse never fires there. On this port FINER is close to chance without out-of-fold lookup (\FinalPortNineFixed) and reaches \FinalPortNineOof{} with it. Self-retrieval is therefore a likely cause of the low score, although out-of-fold lookup also shrinks the trie. The registered hypothesis predicted a decline on the bundled data and in the AS2017 port, so its label is ``not met'' (Appendix~\ref{app:plan}). Reuse adds \StudyOofGap{} points on the bundled data with out-of-fold lookup as well, and FINER without reuse stays within three seed SDs of DKT (\FinalOofMargin{} points).

\begin{table}[t]
\caption{FINER versions, AUC points with seed SDs (five folds, three seeds). The bundled data identify items by skill, the exploratory port by pyKT question ID. $^{*}$Post hoc, from archived cross-check fits.}
\label{tab:finer}
\small
\setlength{\tabcolsep}{5pt}
\begin{tabular}{@{}lccc@{}}
\toprule
& Bundled data & \multicolumn{2}{c}{Port to pyKT} \\
\cmidrule(l){3-4}
Version & AS2009 & AS2017 & AS2009 \\
\midrule
\RowFinerA
\RowFinerB
\RowFinerC
\RowFinerD
\midrule
\RowFinerE
\bottomrule
\end{tabular}
\end{table}

\subsection{Can a prefix audit find the routes? (RQ3)}\label{sec:rq3}
We found these routes model by model. A generic prefix audit finds the network routes, but not the lookup (Table~\ref{tab:audit}).

\paragraph{Planted faults and known paths}
At random initialisation, the audit detects the five planted network faults in every setting down to a strength of $10^{-4}$ and flags \StudyControls{} known-path controls, including KeenKT with only one of its two paths repaired. It never detects the answer in a cached table. FINER behaves in the same way: in its AS2017 port, flipping the current answer changed none of 939 exposed predictions with cached trends and 890 of them with trends recomputed after the edit.

\begin{table}[t]
\caption{Prefix audit at random initialisation. Top: settings in which the audit detects a planted fault (eight backbones, three strengths, two datasets) or flags a known path (six models on two datasets each; KeenKT on AS2009 and AS2015). Bottom: outcomes for pyKT implementations per dataset.}
\label{tab:audit}
\small
\setlength{\tabcolsep}{6pt}
\begin{tabular}{@{}lcc@{}}
\toprule
& AS2009 & NIPS34 \\
\midrule
\multicolumn{3}{@{}l}{\emph{Detected}}\\
\RowAuditA
\RowAuditB
\RowAuditC
\midrule
\multicolumn{3}{@{}l}{\emph{\StudyAuditedN{} pyKT implementations}}\\
\RowAuditD
\RowAuditE
\RowAuditF
\RowAuditG
\bottomrule
\end{tabular}
\end{table}

\paragraph{pyKT implementations}
Of \StudyAuditedN{} implementations, \StudyNativeN{} pass on both datasets. Three more pass without verified upstream assets: DenoiseKT, and hcgKT and cgmKT with placeholder graphs in place of the upstream ones. Two fail. ATKT, known to use future answers \cite{liu2022pykt}, fails (a), (b), (d) and (e), and its corrected version passes. SKVMN fails (d) and (e). In a diagnostic run, copying a tensor before an in-place write removed the change (cause not confirmed). The audit covers pyKT's version, not the original SKVMN code. SKVMN is also the only failure among the ten implementations from IR, web and data-mining venues. The audit leaves out cdfKT, whose dependency did not compile, and five models that need question text.

\paragraph{What a pass means}
A pass says that the network at initialisation showed no route at the tested positions. Training could hide a path; the registered plan required an audit of trained weights only if a known-path control was missed, and none was.

\subsection{What do sibling rows change? (RQ4)}\label{sec:rq4}
An implementation that passes the audit can still receive the answer through sibling rows. On EdNet, scoring every concept row gives AUCs \FinalGapEd{} points above scoring each question once, and most of this gap comes from siblings (Table~\ref{tab:unit}). The pyKT study put the inflation, averaged over its models, at 8.38 points on AS2009 and 13.09 on Algebra \cite{liu2022pykt}. We add EdNet, where the gap is largest, and separate what remains when siblings are not scored.

\begin{table}[t]
\caption{AUC points by scoring unit: ranges over AKT, simpleKT, sparseKT and DTransformer (five folds, one seed). \emph{Siblings}: share of rows whose history has the answer.}
\label{tab:unit}
\small
\setlength{\tabcolsep}{4pt}
\begin{tabular}{@{}lcccc@{}}
\toprule
& & \multicolumn{2}{c}{Concept rows scored} & Question \\
\cmidrule(lr){3-4}
Data & Siblings & All & Without siblings & level \\
\midrule
\RowUnitA
\RowUnitB
\RowUnitC
\RowUnitD
\RowUnitE
\bottomrule
\end{tabular}
\end{table}

\paragraph{Size}
The inflation follows the share of siblings. The gap between concept and question scoring is \FinalGapEd{} points on EdNet, \FinalGapAlg{} on Algebra, \FinalGapAs{} on AS2009, \FinalGapNips{} on NIPS34 and \FinalGapBridge{} on Bridge. When siblings are not scored, \FinalLeftEd{} points remain on EdNet and at most \FinalLeftMax{} on the other datasets. Siblings scored alone reach \FinalSibOnly{} on the first three datasets.

\paragraph{The rest of the EdNet gap}
The remainder appears when concept scores are averaged (Table~\ref{tab:ednet}, post hoc). Both ways of scoring give the same AUC for the first concept of an attempt, \FinalEdFirst{} over the four models. Later concepts, scored from the history before the attempt, reach only \FinalEdLater{} (cause not tested), so averaging lowers the question score to \FinalEdMean. The gap matters when units differ between models: DenoiseKT scores questions directly, so its EdNet gains of 5.19 and 7.06 points over AKT and simpleKT (Table~\ref{tab:gains}) may partly reflect this averaging.

\begin{table}[t]
\caption{Where the rest of the EdNet gap arises: AUC points on matched attempts, by model (five folds, one seed, post hoc). The first three columns use the history before the attempt.}
\label{tab:ednet}
\small
\setlength{\tabcolsep}{4.5pt}
\begin{tabular}{@{}lcccc@{}}
\toprule
& First & Later & Average over & All concept \\
Model & concept & concepts & concepts & rows \\
\midrule
\RowEdnetA
\RowEdnetB
\RowEdnetC
\RowEdnetD
\bottomrule
\end{tabular}
\end{table}

\paragraph{Further checks}
Removing siblings from the input as well lowers EdNet AUC to \FinalDedup, but this also changes the length of the history. On Algebra, the order of AKT and sparseKT changes with the scoring unit (post hoc, one seed; the interval for the late mean spans zero).

\section{What Authors and Reviewers Should Check}\label{sec:check}
The four answers form one argument. Gain directions mostly reproduce (RQ1), but the leads of KeenKT and FINER in our registered comparisons disappear once the routes are closed (RQ2). A network audit finds only KeenKT's route (RQ3), and sibling rows carry the answer even when the network is clean (RQ4). Each route therefore needs its own check (Box~1).

\paragraph{What held and what did not}
In our runs, the gain directions of both anchors, of KeenKT as released and of DenoiseKT on AS2009 and EdNet held, as did DenoiseKT's scores on window AUC under its released settings (post hoc). KeenKT's AS2015 score and FINER's score did not. Nor did two assumptions: that the released KeenKT and FINER predict an answer without access to it, and that their leads in Table~\ref{tab:repair} survive without this access. DenoiseKT's order on NIPS34 changes with the configuration and could not be confirmed.

\begin{figure}[t]
\noindent
\fbox{\begin{minipage}{\dimexpr\columnwidth-2\fboxsep-2\fboxrule\relax}
\footnotesize\setlength{\parindent}{0pt}\setlength{\parskip}{1.5pt}
\textbf{Box 1. What to check and report.}\par
\emph{Network route.} Test current and future inputs before and after fitting: hold the prefix fixed and edit the current answer and later inputs; for recommenders, the target click and later events.\par
\emph{Lookup route.} Rebuild caches: repeat the edit before feature construction to expose a lookup keyed by the target, which a network-only audit misses. Build training lookups out of fold. \emph{Recommenders:} rebuild every cached feature after the edit.\par
\emph{Sibling rows.} Score attempts once, before answer exposure, keeping the history fixed across component rows. \emph{Click logs:} when a click is recorded once per item feature, score the candidate once from the history before its first row.\par
\emph{Reporting.} Report each arm's unit, metric and budget; separate learner and seed uncertainty.
\end{minipage}}
\end{figure}

\paragraph{A recommender example}
Retrieval-augmented recommenders also read a store built before the forward pass, as in the second route. RaSeRec, for example, builds its memory from user sequences and target items in the training data and leaves out the current user's sequence \cite{raserec}; the lookup check tests whether such an exclusion is complete. Suppose, in a hypothetical case, that a next-item recommender receives the items that most often followed the last click, read from a co-occurrence table built on the full log. The target click has then raised its own count. Editing the target in the network's input changes nothing, so a causal-mask test passes; removing it and rebuilding the table can change its score, as with FINER (Section~\ref{sec:rq3}). A temporal split \cite{ji2023leakage,timetosplit2025} closes the route only if the table is also rebuilt from the data before the split.

\paragraph{Reusing and publishing scores}
Both repairs are small. KeenKT needs a running mean and a zeroed first row, and FINER needs one branch disabled. A study that uses either model as a baseline can therefore run a repaired version instead of copying the published score; for KeenKT, the current release contains the repair, among other changes. The published protocols most often omit the test learners, the scoring unit and the seeds (Table~\ref{tab:protocol}), and each takes one line to state.

\section{Artifact}\label{sec:artifact}
The supplement (\SuppURL) contains our code, adapters, rules and aggregate records. A quick start in its README gives the commands and expected AUCs for one fold of each model, for KeenKT and FINER with and without the repair. The core check, which needs neither data nor a GPU, verifies \RevHashed{} result files by hash, regenerates \RevGenerated{} extracted files byte for byte, recomputes the \RevPrimaryLabels{} registered labels, and rebuilds the values of Figure~\ref{fig:dots} and of every table of results. It tests the arithmetic from archived summaries, not the training. A repeat of the network audit with the supplement's files gave the archived outcome for all \StudyAuditedN{} implementations and all planted faults. Learner-level predictions, data and receipts are not included.

We ran KeenKT (911e4e46), FINER (cdc5dc6) and pyKT (ccbaf37), including its DenoiseKT; the released settings come from DenoiseKT's repository (2499805). The supplement lists the hash of every FINER and pyKT file. KeenKT is licensed under Apache 2.0 and pyKT under MIT. We found no licence file for FINER or DenoiseKT, so the supplement contains none of their code (\repo{THIRD\_PARTY.md}); its README shows how to fetch FINER.

\section{Scope}\label{sec:scope}
Our results concern three recent models, two anchors and one library, not the prevalence of leakage in KT or IR. Random learner splits measure transfer to new learners, not over time. The repairs are our own; FINER's authors may prefer another fix. Learner intervals condition on the selected fits, DenoiseKT is compared with baselines at default settings, and FINER's main result rests on one bundled dataset. The library audit covers networks at initialisation. Three questions need new runs: DenoiseKT against equally tuned baselines, KeenKT scored once per question on AS2009, and a prefix audit of trained checkpoints.

\section{Conclusion}\label{sec:conclusion}
Released KT code can let an answer reach its own prediction through the network, a lookup or sibling rows. Retrained with both network paths closed, KeenKT loses its lead over AKT on AS2009 and AS2015; retrained without trend reuse, FINER loses its lead over DKT on its bundled data. DenoiseKT's published scores match its released settings on window, not plain, AUC (post hoc). A network audit finds the network paths but misses a cached lookup, and sibling rows account for most of the gap between concept and question scoring on EdNet. We recommend one check per route before offline gains are compared.

\section*{Use of Generative AI}
Claude Code (Anthropic) and Codex (OpenAI) were used as tools for writing and running code, for checking analyses and for drafting text; the authors reviewed the work and are responsible for all content.

\appendix
\section{Verdict Rules and Statistics}\label{sec:rules}
\markpos{appendixstart}%

\paragraph{Two tiers}
The original score rule required the publication's unit and metric, so checks with an unverified unit or metric would have been labelled incomplete. An amendment of 13 December, written after the eight score checks were read on 11 December, split every label into a local tier, which keeps all \TierOneN{} decisions, and a publication tier for verified unit, metric and protocol, which holds \TierTwoM.

\begin{table}[t]
\caption{Registered rules and labels. A missing or unresolved duplicate run blocks a verdict.}
\label{tab:rules}
\small
\setlength{\tabcolsep}{3pt}
\begin{tabular}{@{}>{\raggedright\arraybackslash}p{0.22\columnwidth}>{\raggedright\arraybackslash}p{0.43\columnwidth}>{\raggedright\arraybackslash}p{0.29\columnwidth}@{}}
\toprule
Claim & Rule & Labels \\
\midrule
Published score & within our mean $\pm$ 2 seed SDs; same unit and metric stipulated & reproduced or not reproduced, under named settings \\
Published gain & our paired gain has the published sign; learner interval excludes 0 & direction reproduced; not separated; opposite direction \\
Baseline shift & our baseline minus the published one & described only \\
KeenKT input edit & effect above 3 seed SDs of the original; interval above 0 & reads future answers; criterion not met \\
Repaired KeenKT vs AKT & interval of the margin relative to 0 & above AKT; not separated; below AKT \\
FINER trie hypothesis & without reuse, out-of-fold lookup lowers AUC by more than 3 seed SDs, and the AS2017 port agrees in direction & met; not met \\
FINER without reuse vs DKT & margin above 3 DKT seed SDs & gain remains; within 3 SDs \\
Audit & pass rule of Section~\ref{sec:audit} in all six conditions & pass; fail; (c) unresponsive; incomplete \\
Planted fault & detected in all 48 settings (8 backbones, 3 strengths, 2 datasets) & detectable; misses listed \\
Known path & expected edits respond by $10^{-6}$ or more in all six conditions & flagged $k$ of 12 \\
\bottomrule
\end{tabular}
\end{table}

\paragraph{Seed SD}
Seed SD is the square root of the mean within-fold sample variance across seeds, so the band describes training variation conditional on the folds. The rule for the FINER trie hypothesis uses the SD of FINER without reuse.

\paragraph{Learner bootstrap}
Each of \RevDraws{} draws samples test learners with replacement and keeps all events of a learner together in both arms and every fit. We compute AUC with half credit for ties, average over seeds within fold and arm, and then average the paired fold differences. The labels use unadjusted 95\% percentile intervals. Holm-adjusted $p$-values within the three families are at most \DrawCheckOriginal{} (supplement). Between \StudyRosterLo{} and \StudyRosterHi{} learners contribute per contrast; KeenKT and AKT share \StudyLearnA{} learners on AS2009 and \StudyLearnB{} on AS2015.

\paragraph{Audit rules}
A planted fault counts as detected if the clean model passes (a) and (b) and responds to (c), and the fault moves (a) or (b) by at least $10^{-6}$. The strengths are 1, $10^{-2}$ and $10^{-4}$; at $10^{-6}$ no scaled fault is detected. The \StudyNativeN{} implementations that pass also meet three further conditions: a planted signal confirms the readout, upstream assets are verified, and edits to the data rows, including the last position of full and padded rows, leave predictions unchanged. In the batch check, \RevBatchFlag{} of \RevBatchPairs{} model--dataset pairs moved by $10^{-\RevBatchPower}$ or more.

\paragraph{Reruns}
Two window margins of DenoiseKT's released settings (NIPS34 and EdNet) were sensitive to the rerun. The gains of DenoiseKT and the anchors, KeenKT's early budgets and the audit have no reruns (\repo{supplement/crosscheck/}).

\section{Analysis Plan and Changes}\label{app:plan}
We recorded the base rules on 10 December 2026 and added dated amendments until 13 December. The registration is internal. From 13 December it has external timestamps, listed by digest; earlier dates rely on file times.

\begin{table}[t]
\caption{KeenKT's original against its joint repair, in AUC points. \emph{Retraining effect}: original minus repaired, trained separately, with 95\% learner-bootstrap intervals. \emph{Input edit}: loss when the current answer and everything later are hidden from the trained original.}
\label{tab:keen}
\small
\setlength{\tabcolsep}{5pt}
\begin{tabular}{@{}lcccc@{}}
\toprule
Data & Original & Repaired & Retraining effect & Input edit \\
\midrule
\multicolumn{5}{@{}l}{\emph{Release-based recipe}}\\
\RowKeenA
\RowKeenB
\multicolumn{5}{@{}l}{\emph{Paper-informed recipe}}\\
\RowKeenC
\RowKeenD
\multicolumn{5}{@{}l}{\emph{Extended release preset}}\\
\RowKeenE
\RowKeenF
\RowKeenG
\multicolumn{5}{@{}l}{\emph{Paper budget, no contrastive learning}}\\
\RowKeenH
\RowKeenI
\multicolumn{5}{@{}l}{\emph{Initial budget, no contrastive learning (no interval over all seeds)}}\\
\RowKeenJ
\RowKeenK
\bottomrule
\end{tabular}
\end{table}

\paragraph{Rules written after partial results}
The KeenKT--AKT rule followed results under earlier budgets, and the FINER rules followed logs with AUCs of \StudyFinEarly{}. For DenoiseKT, the window rule followed means, seed SDs and scaled gaps from \RevPartialRuns{} window runs per dataset, and plain AUC for the gains followed plain gains over QIKT; window AUC gives the same nine signs. The trie hypothesis followed port runs in which out-of-fold lookup raised AUC, the opposite of its prediction, so we treat it as a diagnostic. DenoiseKT's released settings and restricted grid followed the primary results.

\paragraph{Amended readings}
The sparseKT and SAKT runs on AS2015 were rescored under a registered erratum, because an argument error had left out prediction files. The wording on the FINER--DKT margin was corrected after its reading. The DenoiseKT gain reading stopped at a key check before any estimate and resumed after a dated amendment. \repo{supplement/chronology.md} lists the recorded access to files and numbers.

\paragraph{Placement of planned outputs}
The abstract and the placement of outputs differ from the plan, and post hoc comparisons were added. The supplement keeps rerun cases, adjusted $p$-values, audit counts and checks (\repo{supplement/details\_moved\_\allowbreak from\_paper.md}). No registered output, decision or number changed.

\section{Published and Executed Configurations}\label{app:config}
\paragraph{KeenKT}
The released code differs from the paper's equations in the confidence factor, the attention and the temperature. In the release-based recipe, the originals and the AS2009 repair selected a learning rate of $10^{-3}$ and the AS2015 repair $10^{-4}$; all paper-informed fits selected $10^{-3}$. The recipes weight the contrastive and diffusion terms by \StudyKeff{} and by \StudyKpeff{}, respectively. Without contrastive learning, single runs of the original score \FinalClA{} on AS2009, against a published ablation of $84.45\pm0.28$, and \FinalClB{} on AS2015 (described only). For retuning, each model had \StudyRtN{} settings, chosen on fold \StudyFoldZero{} with one seed. In a registered check of the repaired release-based fits, we hid the current answer and everything later, which also changes the batch layout. No fit stayed below the threshold of \KeenProofTol{}; the largest change was \KeenProofPeakB{}. This is consistent with floating-point arithmetic: \StudyEndA{} final positions on AS2009 with unchanged inputs also crossed it (post hoc).

\paragraph{DenoiseKT}
Our tuning selected learning rate $10^{-4}$ and dropout 0.05 on AS2009, $10^{-3}$ and 0.05 on NIPS34, and $10^{-4}$ and 0.1 on EdNet. Dropout 0.05 is below the published minimum. Our tuning and the restricted grid (rates \StudyBgrid{}, dropout 0.1--0.5) use batch size \StudyDBatch{} and width \StudyDBatch{} (published width at most \RevMaxWidth{}). The released settings use batch size \StudyDSmall{} and width 64 or 256 by fold. The restricted grid gives window AUCs of \FinalWindowRestricted. pyKT does not ship the question--concept graph that DenoiseKT loads; we built it with our version of the script that pyKT links to.

\begin{table}[t]
\caption{Scores of the IR anchors and their baselines, in AUC points (descriptive). \emph{Difference}: ours minus the conference value. Every conference and preprint value lies outside two seed SDs of our mean.}
\label{tab:anchors}
\small
\setlength{\tabcolsep}{2.6pt}
\begin{tabular}{@{}llcccc@{}}
\toprule
Data & Model & Conference & Preprint & Ours (SD) & Difference \\
\midrule
\RowAnchorA
\RowAnchorB
\RowAnchorC
\RowAnchorD
\RowAnchorE
\RowAnchorF
\RowAnchorG
\RowAnchorH
\RowAnchorI
\RowAnchorJ
\RowAnchorK
\RowAnchorL
\bottomrule
\end{tabular}
\end{table}

\begin{table}[!t]
\caption{Published protocols and our runs, by model (post hoc). \emph{Differs}: stated in the paper, but the release or our runs differ. \emph{Inferred}: not stated, inferred from matching baseline values or an issue reply. \emph{Open}: not stated. Sources: \repo{supplement/comparability.md}.}
\label{tab:protocol}
\small
\setlength{\tabcolsep}{3.5pt}
\begin{tabular}{@{}lccccc@{}}
\toprule
& KeenKT & FINER & DenoiseKT & sparseKT & AT-DKT \\
\midrule
Number of folds & same & same & same & open & same \\
Test learners & open & differs & open & open & open \\
Scoring unit & open & open & inferred & inferred & inferred \\
Model settings & differs & differs & differs & open & differs \\
Baseline settings & open & differs & differs & open & differs \\
Seeds & open & differs & differs & open & open \\
\bottomrule
\end{tabular}
\end{table}

\FloatBarrier
\noindent\markpos{endcounted}

\bibliographystyle{ACM-Reference-Format}
\bibliography{refs_p2}

\end{document}